%% file: main.tex
\documentclass{article}

\input{preamble}

\title{Temporal alignment of Moticon OpenGo sensor insole data in public human motion datasets}

\author{Yueqian Liu, Yufeng Zheng}

\begin{document}

\maketitle

\input{sections/abstract}

\input{sections/introduction}

\input{sections/methods}

\input{sections/results}

\input{sections/discussion}

\input{sections/data-availability}

\input{sections/code-availability}

\input{sections/references}


\input{sections/appendix}

\end{document}

%% file: preamble.tex
\usepackage{cmap}

\usepackage[T1]{fontenc}
\usepackage[utf8]{inputenc}
\usepackage{lmodern}

\usepackage[a4paper,margin=2.5cm]{geometry}

\usepackage{xcolor}
\usepackage{booktabs}
\usepackage{caption}
\usepackage{enumitem}
\usepackage{array}
\usepackage{tabularx}
\usepackage{longtable}
\newcolumntype{L}[1]{>{\raggedright\arraybackslash}p{#1}}
\newcolumntype{Y}{>{\raggedright\arraybackslash}X}

\usepackage{amsmath}
\usepackage{algorithm}
\usepackage{algpseudocode}
\usepackage{graphicx}
\usepackage{float}
\usepackage{placeins}
\usepackage{tikz}
\usetikzlibrary{arrows.meta,decorations.pathreplacing}
\usepackage{pgfplots}
\usepgfplotslibrary{groupplots}
\pgfplotsset{compat=1.18}
\usepackage{amssymb}

\usepackage[super,comma,sort&compress]{natbib}

\usepackage{url}
\usepackage{hyperref}
\hypersetup{
  hidelinks,
  linkbordercolor = white,
  citebordercolor = white,
  urlbordercolor  = white,
  breaklinks      = true,
}

\usepackage{xurl}


\newcommand{\dataset}[1]{\textsc{#1}}

%% file: sections/abstract.tex
\begin{abstract}
  Moticon OpenGo insoles, being portable and relatively affordable, have been used in public human motion datasets across the clinical, biomechanical, and computer vision communities.
  Temporal alignment is often a prerequisite for downstream analyses. Yet our audit of twelve such datasets found that the temporal alignment released with them was either poor or absent.
  These issues could be attributed to several factors: assuming left and right insole data are synchronised in OpenGo exports; using only discrete events or limited segments rather than all available data to determine alignment; failing to correct clock drift in long recordings; and handling missing data inappropriately.
  The audit involved three steps: aligning each insole independently to an available motion reference; training a contrastive left--right synchronisation model using reference-aligned data; and applying the model to synchronise insoles in datasets without a usable continuous reference.
  To facilitate the reuse of existing datasets that use OpenGo or similar wireless insoles, and to support the preparation of new high-quality datasets, all code and audit results are made publicly available.
\end{abstract}

%% file: sections/introduction.tex
\section*{Introduction}

Pressure-sensing insoles allow foot loading to be recorded as a person moves through a large space or outside the laboratory, extending measurements beyond the coverage of force plates, pressure walkways, and instrumented treadmills\cite{rukmini2024}.
The resulting pressure and force signals describe how the feet interact with the ground, supporting applications from clinical gait assessment\cite{grouvel2022data} to foot contact detection\cite{mourot2022,hoyet2025data} and human motion reconstruction\cite{wu2024}.
Among the available systems, Moticon OpenGo (Insole3)\cite{moticon2021} is a relatively affordable option\cite{rukmini2024}, which partly explains its wide adoption.
To the best of our knowledge, between 2021 and 31 October 2026, it has been used in 17 insole datasets, including six from the computer vision, graphics, and multimedia communities.
Its adoption across multiple public datasets makes OpenGo a relevant focus for improving the usability of existing datasets and informing future data collection.

In most of the datasets we found, insole signals are recorded alongside motion capture, video, and electromyography, so that foot loading can be related to body movement and muscle activity\cite{wang2023,wang2022data,grouvel2023,mourot2022,hori2026}.
Establishing these relationships requires measurements from the different systems to refer to the same instants of movement\cite{lemaire2024,lipfert2009}.
In inverse dynamics, for example, pairing a force measurement with the body configuration from a slightly different instant changes the estimated joint moments and powers.
In walking data, imposing a delay of just 5~ms on ground reaction forces relative to kinematics produced root-mean-square errors of 29\% in ankle moment and 58\% in ankle power at 1.25~m/s, with larger errors at higher walking speeds\cite{lemaire2024}.
Maintaining this temporal correspondence requires more than aligning the start of a recording: differences in device clock rates can cause initially aligned signals to drift apart\cite{lipfert2009}.
A clock-rate difference of 100~parts per million (ppm), for example, accumulates 10~ms of misalignment in 100~s, so a constant offset correction can become inadequate as the recording progresses.
For datasets without a usable external reference, left--right alignment is also important for proper gait analysis, because the timing error propagates into derived measures such as double support time, step time, and symmetry indices\cite{winter2009,sadeghi2000}.

For OpenGo, establishing this correspondence is complicated by the way measurements are timed, exported, and subsequently processed.
Exporting both insoles onto a common time axis can give the impression that their signals are synchronised, even though their independent clocks and separate wireless start commands can leave residual timing differences between the two feet\cite{moticonLeftRightSync,moticonSyncNote}.
The OpenGo App's synchronisation signals can create a similar ambiguity when aligning the insoles with external systems, because wireless communication introduces a delay between these signals and the actual start or end of the insole recording.
Although the manufacturer recommends using the stop signal because this delay is smaller when stopping than when starting, the remaining delay is not quantified, leaving users without a clear indication of the alignment accuracy they can expect\cite{moticonSyncNote}.
Uncertainty also remains over whether an initial alignment holds throughout a recording, as the manufacturer does not quantify clock-rate differences between the insoles and external systems\cite{moticonSyncNote}.
Subsequent processing can further alter the timing preserved in the exported files.
Empty cells or rows in the exported files may represent intervals without samples; removing them and reconstructing time from row indices compresses these intervals, shifting subsequent measurements earlier and introducing abrupt changes in temporal offset.
For live capture streamed wirelessly via the mobile app to the endpoint software, the manufacturer explicitly places responsibility for aligning the forwarded insole data with external measurements on the receiving system\cite{moticonSyncNote}.
Temporal alignment therefore needs to be established from signal content, accounting for offsets, clock-rate differences, and abrupt changes in offset, i.e., breakpoints\cite{sakoe1978,killick2012}.

Of the 17 OpenGo datasets we identified, five failed the pre-audit checks and could not be audited, three were eligible only for left--right audit, and nine could be audited against a reference system.
Here, a reference system means an independent measurement of the same foot motion, from optical motion capture (OMC) or inertial motion capture (IMC), that shares no clock with the insoles.
Table~\ref{tab:specialdata} gives the reasons for excluding some datasets or restricting them to left--right audit, and Table~\ref{tab:refdata} summarises how the authors of the nine datasets with a reference system originally performed temporal alignment, together with our comments on the limitations of their methods.
Our comments draw on the OpenGo properties described above, the dataset papers, and the associated public code.
We therefore conclude that the temporal alignment released with these datasets requires verification and correction, and that left--right alignment also needs checking in the insole-only datasets, because the insole data are direct OpenGo exports without post-processing.
These limitations hinder data sharing and reuse\cite{wilkinson2016}.
To address them, we propose an audit workflow, aiming to provide validated alignment results and to make the datasets easier to use in downstream tasks.

\begin{table}[t]
  \centering
  \setlength{\belowcaptionskip}{4pt}
  \caption{Reasons why some datasets could not be audited or were audited only for left--right sync.}
  \label{tab:specialdata}
  \footnotesize
  \renewcommand{\arraystretch}{1.2}
  \begin{tabularx}{\textwidth}{@{}L{0.21\textwidth}lY@{}}
    \toprule
    Dataset & Audit & Reason \\
    \midrule
    \dataset{Force Scaling} \newline Zelik et al.\cite{zelik2026} & None & Stored as MATLAB \texttt{table} objects (private MCOS\textsuperscript{a} class), which general-purpose readers cannot parse. \\
    \addlinespace[4pt]
    \dataset{SkiTechCoach} \newline Hirano et al.\cite{hirano2025} & None & The official repository provides no data download link as of the audit date. \\
    \addlinespace[4pt]
    \dataset{MultiSenseBadminton} \newline Seong et al.\cite{seong2024} & None & Excessive gaps: many of the IMU recordings contain no data, and the insole recordings have long gaps. \\
    \addlinespace[4pt]
    \dataset{Outdoor Walking} \newline Best et al.\cite{best2023} & None & Only stride-normalised curves and summary statistics are released; continuous raw waveforms are not released. \\
    \addlinespace[4pt]
    \dataset{Smart-Insole} \newline Chatzaki et al.\cite{chatzaki2021} & None & Access requires individual authorisation with a Google account, and there is no public download link. \\
    \midrule
    \dataset{ImbalanSense} \newline Liu et al.\cite{liu2026data} & Left--right sync & Insole-only dataset: no optical, force-plate, or other reference system. \\
    \addlinespace[4pt]
    \dataset{GaitVibe} \newline Dong et al.\cite{dong2026} & Left--right sync & The Vicon/geophone reference was recorded trial by trial, so its clock is not continuous across the insole sessions. \\
    \addlinespace[4pt]
    \dataset{Wipperman} \newline Wipperman et al.\cite{wipperman2024} & Left--right sync & The insole recordings have no simultaneous external reference; the released GaitRec force-plate data form a separate, stance-normalised training cohort. \\
    \bottomrule
  \end{tabularx}
  \par\smallskip
  \noindent{\raggedright\scriptsize\textsuperscript{a}~MCOS, MATLAB Class Object System; IMU, inertial measurement unit.\par}
\end{table}

\begin{table}[t]
  \centering
  \setlength{\belowcaptionskip}{4pt}
  \caption{Authors' temporal alignment of datasets with a reference system and our comments.}
  \label{tab:refdata}
  \footnotesize
  \renewcommand{\arraystretch}{1.2}
  \begin{tabularx}{\textwidth}{@{}L{0.165\textwidth}L{0.11\textwidth}Y L{0.22\textwidth}@{}}
    \toprule
    Dataset & Reference system\textsuperscript{a} & Authors' temporal alignment \newline as described & Comments \\
    \midrule
    \dataset{Step2Motion} \newline Ponton et al.\cite{ponton2026} & OMC \newline Not specified & No detailed description was found. & Alignment needs checking. \\
    \addlinespace[4pt]
    \dataset{PRISM} \newline Hori et al.\cite{hori2026} & OMC \newline OptiTrack & The left and right insoles are aligned separately during the initial jump phase, maximising the cross-correlation between each insole's acceleration and that of its SMPL\cite{loper2015smpl} reference point. & No clock-rate correction; does not use the full recording; improper handling of missing data. \\
    \addlinespace[4pt]
    \dataset{HUMAPS-4D} \newline Dabrowski et al.\cite{dabrowski2026} & OMC \newline Qualisys & The OpenGo App sends a start/stop signal to the Qualisys system, so that all devices start and stop simultaneously. & Trusts the App's signals; assumes good left--right alignment. \\
    \addlinespace[4pt]
    \dataset{WHIP} \newline Boscolo Camiletto et al.\cite{boscolo2026} & OMC \newline The Captury & The OpenGo App's QR code at the start and the jumps at the end of a recording are used to correct the offset and clock drift, with insoles treated separately. & Manual correction; does not use the full recording; low frame rate. \\
    \addlinespace[4pt]
    \dataset{WearGait-PD} \newline Anderson et al.\cite{anderson2026} & IMC \newline Xsens MTw Awinda & The OpenGo App start/stop signal is recorded on the walkway clock; the last insole frame is aligned to the stop-signal edge, and site-specific delays are corrected. The authors claim to correct desynchronised insoles. & Trusts the App's signals. \\
    \addlinespace[4pt]
    \dataset{ADL} \newline Castellaz et al.\cite{castellaz2025data} & IMC \newline Xsens MVN Link & At the start and end of each session, the participant performs seated foot taps with ground contact, creating impact transients in both the force shoes and the insoles for alignment. & Assumes left--right alignment; does not use the full recording; mishandles missing data. \\
    \addlinespace[4pt]
    \dataset{KEDL} \newline Wang et al.\cite{wang2023} & OMC \newline Qualisys & The OpenGo App issues start/stop signals, which start the Xsens system and trigger the Qualisys system. The authors state that offsets were corrected offline using treadmill GRFs and marker data as references. & Assumes good left--right alignment. \\
    \addlinespace[4pt]
    \dataset{HGOM} \newline Grouvel et al.\cite{grouvel2023} & OMC \newline Qualisys & Insoles are matched to the foot IMUs, and the IMUs are matched to the optical system, using shared motion events during synchronisation tasks recorded at the start and end of each session. & Assumes good left--right alignment; releases data on the wrong time scale, making the data unusable. \\
    \addlinespace[4pt]
    \dataset{UnderPressure} \newline Mourot et al.\cite{mourot2022} & IMC \newline Xsens MVN Link & The left and right insoles are aligned separately by matching vertical acceleration peaks from jumps at the start and end of each recording; the two anchors define an affine mapping of insole time onto motion-capture time, correcting offset and clock rate. & Does not use the full recording; improper handling of missing data. \\
    \bottomrule
  \end{tabularx}
  \par\smallskip
  \noindent{\raggedright\scriptsize\textsuperscript{a}~OMC, optical motion capture; IMC, inertial motion capture; GRF, ground reaction force.\par}
\end{table}

The audit workflow contains three stages.
First, each insole is aligned independently to the reference system by matching its inertial signals to those derived from the reference system following a breakpoint search, with the time correction modelled as a piecewise affine time map.
Second, a contrastive left--right synchronisation model is trained on the reference-corrected recordings, using synchronised left--right windows as positives and deliberately shifted windows as negatives\cite{hadsell2006,oord2018}.
Third, for the three datasets without a usable continuous reference, the synchronisation model estimates the left--right offset and a calibrated probability that the two feet are desynchronised.
Where suitable validation data were available, we validated the resulting alignments by applying Newton's second law to the body's centre of mass or by comparing each insole's total force with that recorded by other pressure- or force-sensing equipment\cite{stoggl2017}.
We found offsets of hundreds of milliseconds between the left and right insoles in the OpenGo exports, multiple breakpoints in \dataset{PRISM} and \dataset{WearGait-PD}, and large residual misalignment in datasets that trusted the OpenGo App's signals or followed careful synchronisation procedures, such as \dataset{UnderPressure}.
The full code is open source, and the artefacts are released to support reproducible reuse of the audited datasets, facilitate the audit of datasets collected with similar wireless insoles, and inform the creation of future datasets.

%% file: sections/methods.tex
\section*{Methods}

\subsection*{Insole--Reference Alignment}

The inertial measurement unit integrated in each OpenGo insole records the foot's linear acceleration and angular velocity alongside pressure and force readings.
Integrating an IMU into each insole makes it possible to match the measured foot motion to that derived from the motion reference, and thus build a timestamp map between the insole and reference clocks.
Depending on the dataset, this reference is optical motion capture or a wearable inertial system.
Specifically, we low-pass filter the three-component world-frame acceleration and the three-component angular velocity vectors to a common bandwidth and then compute their Euclidean norms, $a$ and $\omega$, for matching; using vector norms makes the comparison rotation-invariant.
These reference signals are derived separately for each dataset, as the datasets provide motion data in different formats.
The exact derivation procedure and filter settings for each dataset are provided in the code release.

\subsubsection*{Signal Representation and Time Model}

The insole and reference recordings are represented on uniform grids of $N_{\mathrm{OG}}$ and $N_{\mathrm{RF}}$ samples, with sampling rates $f_{\mathrm{OG}}$ and $f_{\mathrm{RF}}$, respectively.
The indices with available observations are collected in $\mathcal{V}_{\mathrm{OG}}\subseteq\{0,\dots,N_{\mathrm{OG}}-1\}$ and $\mathcal{V}_{\mathrm{RF}}\subseteq\{0,\dots,N_{\mathrm{RF}}-1\}$; the remaining indices have no observations.
We represent the insole and reference signals as two-channel discrete-time sequences $\mathcal{X}$ and $\mathcal{Y}$, respectively:
\begin{equation}
    \label{eq:timeseries}
    \begin{aligned}
        \mathcal{X}
            &= \{\mathbf{x}[n]\}_{n\in \mathcal{V}_{\mathrm{OG}}},
            & \mathbf{x}[n]
            &= \begin{bmatrix} a_{\mathrm{OG}}[n] & \omega_{\mathrm{OG}}[n] \end{bmatrix}^{\top}
                \in \mathbb{R}^{2}, \\
        \mathcal{Y}
            &= \{\mathbf{y}[m]\}_{m\in \mathcal{V}_{\mathrm{RF}}},
            & \mathbf{y}[m]
            &= \begin{bmatrix} a_{\mathrm{RF}}[m] & \omega_{\mathrm{RF}}[m] \end{bmatrix}^{\top}
                \in \mathbb{R}^{2}.
    \end{aligned}
\end{equation}
On their respective clocks, insole sample $n$ and reference sample $m$ have times
\begin{equation}
    \label{eq:id2t}
    t_{\mathrm{OG}}[n] = \frac{n}{f_{\mathrm{OG}}},
    \qquad
    t_{\mathrm{RF}}[m] = \frac{m}{f_{\mathrm{RF}}}.
\end{equation}
Let $\mathcal{T}_{\mathrm{OG}}$ and $\mathcal{T}_{\mathrm{RF}}$ denote the continuous insole and reference time axes, respectively.
Our temporal alignment is a residual time transform $\tau_r \colon \mathcal{T}_{\mathrm{RF}} \to \mathcal{T}_{\mathrm{RF}}$ performed after the dataset's nominal alignment $\tau_0 \colon \mathcal{T}_{\mathrm{OG}} \to \mathcal{T}_{\mathrm{RF}}$.
The overall transform $\tau \colon \mathcal{T}_{\mathrm{OG}} \to \mathcal{T}_{\mathrm{RF}}$ is the composition of the two transforms,
\begin{equation}
    \label{eq:tfcompo}
    \tau = \tau_r \circ \tau_0,
    \qquad
    \tau(t) = (\tau_r \circ \tau_0)(t) = \tau_r\bigl(\tau_0(t)\bigr).
\end{equation}
The reference-clock times of insole sample $n$ after the nominal alignment and after the overall transform, respectively, are
\begin{equation}
    \label{eq:tstar}
    t^{\tau_0}_{\mathrm{OG}}[n] := \tau_0\bigl(t_{\mathrm{OG}}[n]\bigr),
    \qquad
    t^{\tau}_{\mathrm{OG}}[n] := \tau\bigl(t_{\mathrm{OG}}[n]\bigr)
        = \tau_r\bigl(t^{\tau_0}_{\mathrm{OG}}[n]\bigr).
\end{equation}
Neither time necessarily coincides with a reference sample time $t_{\mathrm{RF}}[m]$, so the corresponding reference values are obtained by interpolation where possible.

We use a not-a-knot cubic spline\cite{deboor1978} $\mathbf{s}_{\mathcal{Y}}(t)$ to interpolate the reference signal.
The spline is built separately on each maximal consecutive stretch of $\mathcal{V}_{\mathrm{RF}}$, so a single missing reference sample interrupts a stretch: no interpolation crosses a missing sample and no value is extrapolated beyond the recorded range.
Within a stretch $\mathcal{K}_{\mathrm{RF}}$, on each sampling interval with $m,m+1\in\mathcal{K}_{\mathrm{RF}}$, the interpolant is a cubic
\begin{equation}
    \label{eq:spline}
    \mathbf{s}_{\mathcal{Y}}(t)
    =
    \sum_{k=0}^{3}\mathbf{c}_{m,k}\,
    \bigl(t-t_{\mathrm{RF}}[m]\bigr)^{k},
    \qquad
    t\in\bigl[t_{\mathrm{RF}}[m],\,t_{\mathrm{RF}}[m+1]\bigr],
\end{equation}
where the two-channel coefficients $\mathbf{c}_{m,k}\in\mathbb{R}^{2}$ are uniquely determined by the interpolation conditions $\mathbf{s}_{\mathcal{Y}}\bigl(t_{\mathrm{RF}}[m]\bigr)=\mathbf{y}[m]$ at every sample, continuity of the first and second derivatives at the interior samples, and the not-a-knot end conditions.
Stretches with two samples reduce to linear interpolation, stretches with three samples reduce to quadratic interpolation, and on a single-sample stretch the interpolant is defined only at that sample's timestamp.
For each transform $\phi \in \{\tau_0,\tau\}$, evaluating the spline at the transformed insole times yields the reference sequence
\begin{equation}
    \label{eq:refseries}
    \mathcal{Y}^{\phi}
    =
    \bigl\{\mathbf{y}^{\phi}[n]\bigr\}_{n\in\mathcal{S}_{\phi}},
    \qquad
    \mathbf{y}^{\phi}[n]
    =
    \mathbf{s}_{\mathcal{Y}}\bigl(t^{\phi}_{\mathrm{OG}}[n]\bigr)
    \in \mathbb{R}^{2},
\end{equation}
where $\mathcal{S}_{\phi}$ is the set of indices $n$ of samples whose transformed time lies in the spline's domain $\mathcal{T}_{\mathcal{Y}}$,
\begin{equation}
    \label{eq:admissible}
    \mathcal{S}_{\phi}
    =
    \bigl\{\, n \in \mathcal{V}_{\mathrm{OG}} : t^{\phi}_{\mathrm{OG}}[n] \in \mathcal{T}_{\mathcal{Y}} \,\bigr\}.
\end{equation}
The domain $\mathcal{T}_{\mathcal{Y}}$ is the union of the time spans of the maximal consecutive stretches $\mathcal{K}_{\mathrm{RF}}\subseteq\mathcal{V}_{\mathrm{RF}}$,
\begin{equation}
    \label{eq:refdomain}
    \mathcal{T}_{\mathcal{Y}}
    =
    \bigcup_{\mathcal{K}_{\mathrm{RF}}} J_{\mathcal{K}_{\mathrm{RF}}}
    \subseteq \mathcal{T}_{\mathrm{RF}},
    \qquad
    J_{\mathcal{K}_{\mathrm{RF}}}
    =
    \bigl[t_{\mathrm{RF}}[\min\mathcal{K}_{\mathrm{RF}}],\,t_{\mathrm{RF}}[\max\mathcal{K}_{\mathrm{RF}}]\bigr].
\end{equation}

Following the nominal alignment, the residual time transform $\tau_r$ on the reference time base $\mathcal{T}_{\mathrm{RF}}$ is defined as an affine transform,
\begin{equation}
    \label{eq:taur}
    \tau_r(t) = t - \delta - \rho\,(t - t_c),
\end{equation}
where $\delta$ is the time offset, $\rho$ is the dimensionless relative rate adjustment, and $t_c$ is the anchor time at which the offset is defined.
Thus, $\delta$ directly quantifies the temporal shift at the anchor time: $\delta = t_c - \tau_r(t_c)$.
The anchor time is chosen as the information-weighted temporal centroid over the overlap domain $\mathcal{D}$ (defined below) to locally decouple the offset and rate parameters,
\begin{equation}
    \label{eq:tcint}
    t_c
    =
    \int_{\mathcal{D}} w(t)\,t\,dt
    \Big/
    \int_{\mathcal{D}} w(t)\,dt,
    \qquad
    w(t)
    =
    \left\lVert
    \frac{d}{dt}\mathbf{s}_{\mathcal{Y}}(t)
    \right\rVert^{2}.
\end{equation}
The domain $\mathcal{D}$ is the portion of the reference domain covered by the nominally aligned, usable insole observations,
\begin{equation}
    \label{eq:tcdomain}
    \mathcal{D}
    =
    \mathcal{T}_{\mathcal{Y}}
    \cap
    \bigcup_{\mathcal{K}_{\mathrm{OG}}\subseteq\mathcal{V}_{\mathrm{OG}}}
    \bigl[
        t^{\tau_0}_{\mathrm{OG}}[\min\mathcal{K}_{\mathrm{OG}}],
        \,
        t^{\tau_0}_{\mathrm{OG}}[\max\mathcal{K}_{\mathrm{OG}}]
    \bigr],
\end{equation}
where $\mathcal{K}_{\mathrm{OG}}$ ranges over the maximal consecutive stretches of usable insole observations, so that $\mathcal{D}$ excludes gaps in either stream.
The weight $w(t)$ is the squared norm of the local derivative of the reference spline.
With this weighting, $\delta$ corresponds to the minimum-variance linear unbiased estimate of the offset under a local linearisation of the signal-matching residual and thus represents the overall offset across the entire sequence.

\subsubsection*{Coarse-to-Fine Residual Alignment}

The residual alignment is estimated by maximising the multichannel normalised cross-correlation (NCC) over the offset and relative rate adjustment:
\begin{equation}
    \label{eq:alignment}
    \max_{\delta,\rho} r_{\mathcal{C}}(\delta,\rho)
    \quad \text{s.t.}\quad
    \delta\in[\delta^-,\delta^+],\quad
    \rho\in[\rho^-,\rho^+],
\end{equation}
where $[\delta^-,\delta^+]$ and $[\rho^-,\rho^+]$ are the residual parameter ranges; $\rho^+<1$ ensures that $\tau_r$ preserves time order and $|\mathcal{C}|\ge 2$ is required for the NCC to be defined.
The offset interval $[\delta^-,\delta^+]$ is centred on an initial search offset, which is zero for a single-segment fit or supplied by the breakpoint search below.
The multichannel NCC $r_{\mathcal{C}}$ is evaluated on the common support $\mathcal{C}$:
\begin{equation}
    \label{eq:ncc}
    r_{\mathcal{C}}(\delta,\rho)
    =
    \frac{
        \displaystyle\sum_{n\in\mathcal{C}}
        \bigl\langle \tilde{\mathbf{x}}[n]-\bar{\tilde{\mathbf{x}}},\ \tilde{\mathbf{y}}^{\tau}[n]-\bar{\tilde{\mathbf{y}}}^{\tau}\bigr\rangle
    }{
        \sqrt{\displaystyle\sum_{n\in\mathcal{C}}\|\tilde{\mathbf{x}}[n]-\bar{\tilde{\mathbf{x}}}\|^2}\;
        \sqrt{\displaystyle\sum_{n\in\mathcal{C}}\|\tilde{\mathbf{y}}^{\tau}[n]-\bar{\tilde{\mathbf{y}}}^{\tau}\|^2}
    },
    \qquad
    \bar{\tilde{\mathbf{x}}}=\frac{1}{|\mathcal{C}|}\sum_{n\in\mathcal{C}}\tilde{\mathbf{x}}[n],
    \qquad
    \bar{\tilde{\mathbf{y}}}^{\tau}
    =\frac{1}{|\mathcal{C}|}\sum_{n\in\mathcal{C}}\tilde{\mathbf{y}}^{\tau}[n],
\end{equation}
where $\tilde{\mathbf{x}}[n]$ and $\tilde{\mathbf{y}}^{\tau}[n]$ are the standardised insole and interpolated reference samples:
\begin{equation}
    \label{eq:standardisation}
    \tilde{\mathbf{x}}[n]
    = (\mathbf{x}[n]-\boldsymbol{\mu}_{\mathcal{X}}) \oslash \boldsymbol{\sigma}_{\mathcal{X}},
    \qquad
    \tilde{\mathbf{y}}^{\tau}[n]
    = (\mathbf{y}^{\tau}[n]-\boldsymbol{\mu}_{\mathcal{Y}}) \oslash \boldsymbol{\sigma}_{\mathcal{Y}}.
\end{equation}
The vectors $\boldsymbol{\mu}_{\mathcal{X}}$ and $\boldsymbol{\sigma}_{\mathcal{X}}$ contain the channel-wise means and standard deviations of the usable insole observations over $\mathcal{V}_{\mathrm{OG}}$; $\boldsymbol{\mu}_{\mathcal{Y}}$ and $\boldsymbol{\sigma}_{\mathcal{Y}}$ are the corresponding vectors for the reference observations over $\mathcal{V}_{\mathrm{RF}}$.
The operator $\oslash$ denotes element-wise division.
The common support $\mathcal{C}$ contains the insole samples that remain admissible for every candidate in the parameter ranges:
\begin{equation}
    \label{eq:commonsupport}
    \mathcal{C}
    =
    \bigcap_{\substack{\delta\in[\delta^-,\delta^+]\\ \rho\in[\rho^-,\rho^+]}}
    \mathcal{S}_{\tau}
    =
    \bigl\{\, n\in\mathcal{V}_{\mathrm{OG}} :
    [t_n^-,t_n^+] \subseteq \mathcal{T}_{\mathcal{Y}}
    \,\bigr\},
\end{equation}
where $\mathcal{S}_{\tau}$ is evaluated for each candidate pair $(\delta,\rho)$.
For $d_n=t^{\tau_0}_{\mathrm{OG}}[n]-t_c$, the endpoints of the transformed time range are
\begin{equation}
    \label{eq:timerange}
    t_n^- = t^{\tau_0}_{\mathrm{OG}}[n]-\delta^+-\max\{\rho^-d_n,\rho^+d_n\},
    \qquad
    t_n^+ = t^{\tau_0}_{\mathrm{OG}}[n]-\delta^--\min\{\rho^-d_n,\rho^+d_n\}.
\end{equation}
The common support is the largest sample set on which the interpolated reference is defined for every candidate, so all candidates are scored on the same samples and their NCC values are comparable.
The NCC is defined only when both centred signal energies in the denominator of \eqref{eq:ncc} are non-zero; candidates for which either energy vanishes are excluded.

A wide parameter range can make the common support $\mathcal{C}$ unnecessarily small and increase the risk of losing useful information near the start and the end of a sequence.
To retain more observations, we first localise the search and then solve \eqref{eq:alignment} on the resulting local common support.
For the localisation, we evaluate the NCC on a coarse grid
\begin{equation}
    \label{eq:coarsegrid}
    \mathcal{G}\subseteq[\delta^-,\delta^+]\times[\rho^-,\rho^+].
\end{equation}
Each candidate $(\delta,\rho)$ is scored on its own admissible set $\mathcal{S}_{\tau}$, using \eqref{eq:ncc} with $\mathcal{S}_{\tau}$ in place of $\mathcal{C}$.
Because these sets can differ between candidates, the coarse scores are used only to propose a local search region.
Let $\mathcal{G}_{\mathrm{valid}}\subseteq\mathcal{G}$ contain the candidates for which the NCC is defined, and let
\begin{equation}
    p^\star=\max_{(\delta,\rho)\in\mathcal{G}_{\mathrm{valid}}}r_{\mathcal{S}_{\tau}}(\delta,\rho)
\end{equation}
denote the peak NCC value.
The near-peak candidates are
\begin{equation}
    \label{eq:localgrid}
    \mathcal{G}_{\epsilon}
    =
    \bigl\{\,(\delta,\rho)\in\mathcal{G}_{\mathrm{valid}}:
    r_{\mathcal{S}_{\tau}}(\delta,\rho)\ge p^\star-\epsilon\,\bigr\},
\end{equation}
where $\epsilon\ge 0$ is the NCC tolerance.
We then form the smallest axis-aligned box containing $\mathcal{G}_{\epsilon}$, extend it by one coarse grid step on each side, and clip it to the original parameter ranges.
The resulting local region is denoted by $\mathcal{B}$, with common support
\begin{equation}
    \label{eq:localsupport}
    \mathcal{C}_{\mathrm{loc}}
    =
    \bigcap_{(\delta,\rho)\in\mathcal{B}}\mathcal{S}_{\tau}.
\end{equation}
Since $\mathcal{B}$ is contained in the original parameter ranges, $\mathcal{C}\subseteq\mathcal{C}_{\mathrm{loc}}$.

We then solve \eqref{eq:alignment} over $\mathcal{B}$ with $\mathcal{C}_{\mathrm{loc}}$ in place of $\mathcal{C}$ on an initially uniform fine grid, so that all final candidates are scored on the same samples; if near-peak candidates reach a boundary of $\mathcal{B}$ strictly inside the original parameter ranges, the box is widened and $\mathcal{C}_{\mathrm{loc}}$ is recomputed before re-scoring.
Whenever the resulting near-peak region is sparsely sampled along the rate axis, we adaptively halve the rate grid spacing around those rate values on the same fixed support $\mathcal{C}_{\mathrm{loc}}$ until the plateau is adequately sampled or a minimum rate step is reached.
From this fine grid, we obtain the optimal parameters $(\hat{\delta},\hat{\rho})$ to sub-grid precision in two sequential one-dimensional steps: first, $\hat{\rho}$ is determined by fitting a parabola through the maximum of the rate profile $\max_{\delta} r_{\mathcal{C}_{\mathrm{loc}}}(\delta,\rho)$ and its adjacent grid points; second, $r_{\mathcal{C}_{\mathrm{loc}}}(\delta,\hat{\rho})$ is evaluated along the $\delta$ grid at $\hat{\rho}$ and refined analogously to yield $\hat{\delta}$.
If no valid candidate exists at the coarse stage, $\mathcal{C}_{\mathrm{loc}}$ has insufficient samples, or no fine-grid candidate has a defined NCC, the initial search offset is retained and the rate adjustment is set to zero.
To characterise parameter uncertainty and offset--rate coupling, we fit a local quadratic surface by least squares to the near-peak cells around the maximum when they form a single connected component, reporting the area and tilt of its contour at the plateau tolerance as a plateau ellipse.
Finally, because both the coarse and fine searches evaluate the cubic spline $\mathbf{s}_{\mathcal{Y}}$ and multichannel NCC across many $(\delta,\rho)$ candidates, the grid evaluations are GPU-accelerated, using custom CUDA kernels via Triton on NVIDIA GPUs and Metal Performance Shaders (MPS) via PyTorch on Apple Silicon, with a CPU fallback.

\subsubsection*{Breakpoint Search}

Although a single global affine transform $\tau_r$ accounts for a constant offset and steady clock-rate drift, applying it to datasets such as \dataset{PRISM} and \dataset{WearGait-PD} left substantial residual misalignment.
Sliding-window NCC analysis revealed that the locally optimal offset remained stable or drifted smoothly over extended intervals, interrupted by abrupt jumps arising when dropped insole packets were removed without preserving gaps or when wireless recording was interrupted.
We therefore generalise $\tau_r$ to a piecewise affine time map partitioned at $K$ ordered breakpoint times $t_{b,1} < \dots < t_{b,K}$, with the $j$-th segment governed by
\begin{equation}
    \label{eq:piecewise_taur}
    \tau_{r,j}(t) = t - \delta_j - \rho_j\,(t - t_{c,j}),
\end{equation}
where each segment's anchor time $t_{c,j}$ and parameters $(\hat{\delta}_j, \hat{\rho}_j)$ are fitted independently via the coarse-to-fine residual alignment above, centred on an initial search offset from the breakpoint search.

Candidate breakpoints are detected via recursive binary segmentation on the nominally aligned signals, evaluating constant offsets $d$ at spacing $1/f_{\mathrm{OG}}$ within a local search window around each interval's search centre, which is initialised at zero for the full recording.
For an interval $[a,b)$ and a candidate split index $k$ dividing it into left and right sub-intervals above a minimum duration, each side selects its NCC-maximising constant offset ($d_1$ and $d_2$), and the split is scored on the common admissible sample set $\mathcal{U}_k$ shared by both the two-segment and single-offset models via the fractional reduction in sum of squared errors (SSE),
\begin{equation}
    \label{eq:splitgain}
    g(k) = 1 - \frac{\mathrm{SSE}_{\mathrm{left}}(d_1) + \mathrm{SSE}_{\mathrm{right}}(d_2)}{\displaystyle\min_{d}\,\mathrm{SSE}_{\mathrm{whole}}(d)},
\end{equation}
where $\mathrm{SSE}_{\mathrm{left}}$, $\mathrm{SSE}_{\mathrm{right}}$, and $\mathrm{SSE}_{\mathrm{whole}}$ are evaluated over $\mathcal{U}_k$ and the denominator is minimised over all constant offsets within the interval's search window covering $\mathcal{U}_k$.
A candidate split $k$ is eligible only when each sub-interval has sufficient common samples in $\mathcal{U}_k$ and sufficient admissible samples in the window immediately adjacent to $k$ under its nominated offset, preventing splits inside sampling gaps; ineligible splits are assigned $g(k) = -\infty$, and $g(k)$ is smoothed with a centre-anchored median filter.
The split at the midpoint of the first plateau of equal maxima on the filtered curve is accepted as a breakpoint when its unfiltered relative SSE reduction, the implied offset jump $|d_2 - d_1|$, and the NCC on each sub-interval all exceed specified thresholds.
On acceptance, the search recurses on both sub-intervals using $d_1$ and $d_2$ as their new search centres, allowing cumulative jumps to exceed a single search window; once recursion finishes, adjacent segments whose re-estimated optimal offsets differ by less than the minimum step threshold are merged.

After fitting $(\hat{\delta}_j, \hat{\rho}_j)$ on each candidate segment, we prune spurious breakpoints and verify that segmentation improves the alignment.
Because binary segmentation scores splits using constant offsets, steady clock drift over a long recording can produce spurious splits along a single continuous drift line.
We therefore evaluate the offset jump implied by the adjacent fitted lines at each breakpoint $t_{b,j}$,
\begin{equation}
    \label{eq:bpstep}
    \Delta\delta_j
    =
    \bigl[\hat{\delta}_{j+1} + \hat{\rho}_{j+1}\,(t_{b,j} - t_{c,j+1})\bigr]
    -
    \bigl[\hat{\delta}_{j} + \hat{\rho}_{j}\,(t_{b,j} - t_{c,j})\bigr],
\end{equation}
and iteratively merge breakpoints with small $|\Delta\delta_j|$ whenever merging incurs negligible loss in common-support NCC.
Next, starting with the smallest $|\Delta\delta_j|$, we iteratively merge, regardless of these checks, any remaining breakpoint adjacent to a segment whose timing parameters are not reliably identified: a segment without a fitted affine map, with weak physical motion, or with a rate plateau reaching a boundary of the rate search range.
We then compare the remaining segmented alignment ($r_{\mathrm{seg}}$) against a single global affine fit ($r_{\mathrm{single}}$) on their common support, retaining the breakpoints only if they eliminate a substantial fraction of the single-segment misfit $1 - r_{\mathrm{single}}$.
Once breakpoint selection has completed independently for both feet in a recording, whenever a confirmed breakpoint on one foot has no confirmed partner on the other foot within a specified time window, we re-accept the other foot's rejected search candidate with the largest SSE reduction in that window and refit that foot's piecewise affine map using the candidate's nominated side offsets, without re-enforcing the drift-merging, identifiability, or misfit checks.
Finally, we re-run breakpoint detection on the corrected signals to flag any residual unmodelled steps.

\subsection*{Left--Right Insole Alignment}

Certain datasets are delivered in a wireless OpenGo configuration in which the two insoles are clocked independently, so the export does not by itself guarantee that the left and right streams remain in step, and nothing outside the insoles supplies a trusted time base against which that alignment could be measured.
The correction must therefore be inferred from the two insole streams alone.
Waveform comparison offers little help here, as the two devices sit on different feet and record different signals.
What does carry information is the biomechanical consistency between the limbs: in gait, jumping, and most other human movements, the kinematics and plantar loading of the two feet follow a repeatable relation---alternating stance phases, near-coincident bilateral force peaks---that survives only while the two streams share a correct time base.
We encode this relation in a learned left--right synchronisation model to avoid constructing rules manually.

The model receives a window of standard OpenGo signals from both insoles and returns a scalar alignment score, larger when the two sides are better aligned in time.
It is trained using contrastive learning: positives come from recordings that the insole--reference procedure already placed on a common timeline and that passed quality checks, so their left and right channels are known to be synchronised; negatives are the same windows with the right side displaced by an artificial offset, with offset ranges chosen using force autocorrelation to exclude multiples of a full or half stride so that the encoder cannot succeed by matching gait periodicity rather than millisecond-level timing.
At inference time, up to nine candidate windows are sampled uniformly across a recording, filtered to retain active and complete segments, and scored across candidate time shifts to form an average score-versus-shift curve from which the optimal offset is determined and applied to align the two insoles.

\subsubsection*{Signals and Left--Right Synchronisation Model}

We treat the insole measurements as observations of the human biomechanical state.
Specifically, let human motion over continuous time $t \in \mathbb{R}$ be governed by a latent whole-body state $z(t)$ evolving on a biomechanical manifold $\mathcal{M}$.
Under the standard OpenGo configuration, the left and right insoles map this state through measurement operators $\mathcal{H}_L, \mathcal{H}_R \colon \mathcal{M} \to \mathbb{R}^C$, recording $C = 6$ channels that comprise total force $F$, three-axis acceleration $\mathbf{a} \in \mathbb{R}^3$, and centre of pressure $\mathbf{p} \in \mathbb{R}^2$.
On the discrete grid $t_i = i\Delta t$ with sampling interval $\Delta t = 10\,\mathrm{ms}$, the ideally synchronised left and right signals take the form
\begin{equation}
    \label{eq:lr_ideal}
    \tilde{\mathbf{u}}_L[i] = \mathcal{H}_L\bigl(z(t_i)\bigr) + \boldsymbol{\varepsilon}_L[i],
    \qquad
    \tilde{\mathbf{u}}_R[i] = \mathcal{H}_R\bigl(z(t_i)\bigr) + \boldsymbol{\varepsilon}_R[i],
\end{equation}
where $\boldsymbol{\varepsilon}_L[i], \boldsymbol{\varepsilon}_R[i] \in \mathbb{R}^C$ denote measurement noise.
In practice, the desynchronisation of insole clocks introduces an unknown constant frame offset $l^* \in \mathbb{Z}$ into the exported signals $\bigl(\mathbf{u}_L[i],\, \mathbf{u}_R[i]\bigr)_{i=0}^{N-1}$:
\begin{equation}
    \label{eq:lr_offset}
    \mathbf{u}_L[i] = \tilde{\mathbf{u}}_L[i],
    \qquad
    \mathbf{u}_R[i] = \tilde{\mathbf{u}}_R[i - l^*].
\end{equation}
In principle, this pure-shift model neglects clock-rate differences between the two insoles, which could degrade alignment accuracy over long recordings.
Nevertheless, because the two insoles share identical clock hardware and configuration, their relative clock-rate difference is expected to be small and unlikely to accumulate into an appreciable timing error on the relatively coarse 10~ms export grid over the recording durations considered; we therefore model left--right misalignment purely as a frame shift.

To quantify how well the left and right sequences are aligned, we introduce two time-resolved one-dimensional convolutional networks,
\begin{equation}
    \label{eq:lr_operators}
    f_\theta, g_\xi \colon \mathbb{R}^{C \times W} \to \bigl(\mathbb{S}^{D-1}\bigr)^{W'},
    \qquad
    \mathbf{q} = f_\theta(\mathbf{U}_{L,s}),
    \qquad
    \mathbf{k}(l) = g_\xi(\mathbf{U}_{R,s+l}),
\end{equation}
which map a $W$-frame left window $\mathbf{U}_{L,s}$ starting at frame $s$ and a shifted right window $\mathbf{U}_{R,s+l}$ starting at frame $s+l$ onto unit-norm latent sequences of downsampled length $W'$ and feature dimension $D$.
In effect, $f_\theta$ and $g_\xi$ project contemporaneous left and right dynamics arising from $z(t)$ onto a shared direction in latent space.
For a single window pair, the alignment score is the output of the learned left--right synchronisation model:
\begin{equation}
    \label{eq:lr_window_score}
    S_{\theta,\xi}\bigl(\mathbf{U}_{L,s},\, \mathbf{U}_{R,s+l}\bigr)
    \triangleq
    \sum_{j=1}^{W'} m_j \, \bigl\langle \mathbf{q}_{:,j},\, \mathbf{k}(l)_{:,j} \bigr\rangle
    \Big/
    \sum_{j=1}^{W'} m_j,
\end{equation}
i.e., the mean per-step cosine similarity over valid embedded steps marked by a binary mask $m_j \in \{0, 1\}$, where $m_j = 1$ on unpadded signal steps and $m_j = 0$ on trailing zero-padded steps of shorter windows, ensuring a positive denominator for every non-empty window. By definition, higher scores indicate better temporal alignment.

The neural networks $f_\theta$ and $g_\xi$ are implemented following an asymmetric query--key architecture, and are mathematically written as:
\begin{equation}
    \label{eq:lr_branches}
    f_\theta = \operatorname{norm} \circ h \circ p_q \circ b_q,
    \qquad
    g_\xi = \operatorname{norm} \circ p_k \circ b_k.
\end{equation}
The backbones $b_q$ and $b_k$ are identical five-layer one-dimensional convolutional networks with kernel size $7$, channel count $192$, batch normalisation, GELU activations, and stride-$2$ downsampling in the first layer, reducing the temporal length to $W' = \lceil W/2 \rceil$.
The projection heads $p_q$ and $p_k$ are identical two-layer $1\times 1$ convolutional multilayer perceptrons mapping to dimension $D = 128$, whereas $h$ is a query-exclusive two-layer $1\times 1$ convolutional prediction head of width $128$.
The prediction head $h$ then acts as a cross-foot translator, predicting the contemporaneous state of the right foot from the left-foot representation to bridge the asymmetry between $\mathcal{H}_L$ and $\mathcal{H}_R$.
Finally, $\operatorname{norm}$ applies step-wise $\ell_2$ normalisation along the feature dimension, so that the score in \eqref{eq:lr_window_score} is a cosine similarity.
The key-branch parameters $\xi$ receive no gradient updates during training, and instead track the query-branch encoder weights $\theta_{\mathrm{enc}} \subset \theta$ of $b_q$ and $p_q$ via an exponential moving average $\xi \leftarrow \gamma\,\xi + (1-\gamma)\,\theta_{\mathrm{enc}}$ with momentum $\gamma = 0.99$, so that both encoders extract a shared single-foot state representation.

\subsubsection*{Model Training and Inference}

We draw positive pairs from recordings in seven reference-aligned datasets, retaining a recording only when both feet reach a post-correction insole--reference NCC of at least 0.9 and the recording passes the quality checks.
Each foot's signal is mapped onto the reference clock via its piecewise affine time transform, linearly interpolated onto the 10~ms grid within each segment, and bridged over interior gaps of at most 5~frames; contiguous intervals with data on both feet, lasting at least 6~s, are retained as synchronised runs.
From these runs, we slide a 768-frame (7.68~s) window at a 25-frame (0.25~s) stride---zero-padding shorter windows with padded steps masked out---and retain only active windows in which each foot shows a total-force standard deviation of at least 50~N and at least three loading onsets.
Each positive pair is accompanied by eight negative windows formed by shifting the right-foot window by an offset of random sign whose magnitude is drawn uniformly from 50--200~ms or, with 15\% probability, from a smaller \mbox{30--50~ms} range of hard negatives; when periodic gait is detected from left-foot force autocorrelation, offsets within 40~ms of any integer multiple of a full or half stride are rejected and redrawn.
Within each dataset, subjects are partitioned into training, validation, and test splits at a target ratio of 70:15:15 to prevent cross-split leakage.

The left--right synchronisation model is trained under the MoCo~v3 framework\cite{chen2021mocov3} by sampling active windows from the training split in proportion to each synchronised run's usable length.
Signals are standardised per channel using the training-split mean and standard deviation pooled across both feet, and each training window independently undergoes timing-preserving value-domain augmentations comprising per-channel gain scaling, smooth amplitude warping, per-channel baseline offset, Gaussian noise, and channel dropout.
Within each mini-batch, the query branch $f_\theta$ encodes the left-foot window as the query, and the key branch $g_\xi$ encodes the synchronised right-foot window and the eight shifted right-foot windows as the positive and negative keys, respectively; each pair is scored with $S_{\theta,\xi}$ \eqref{eq:lr_window_score}, and we minimise the batch-averaged InfoNCE loss, computed as the negative log of the softmax over the temperature-scaled positive and eight negative scores.
We optimise the query-branch parameters $\theta$ using AdamW with a linear-warmup, cosine-annealing learning-rate schedule and update the key-branch parameters $\xi$ via the momentum exponential moving average.
After each epoch, the area under the receiver operating characteristic curve (AUROC) separating synchronised from shifted pairs is evaluated on a fixed set of validation windows to select the best checkpoint and trigger early stopping.

Similarly, left--right insole alignment is formulated as an optimisation problem over the integer frame shift $l \in \mathbb{Z}$, seeking the optimal shift that synchronises the left and right sequences.
To restrict inference to active, gap-free segments, we aggregate $S_{\theta,\xi}$ across multiple windows and search within a radius of $r$ frames around the valid anchors $\mathcal{A}$:
\begin{equation}
    \label{eq:lr_alignment}
    \max_{l \in \mathbb{Z}}\;
    \frac{1}{|\mathcal{I}_w|} \sum_{s \in \mathcal{I}_w} S_{\theta,\xi}\bigl(\mathbf{U}_{L,s},\, \mathbf{U}_{R,s+l}\bigr)
    \quad \text{s.t.} \quad
    l \in \Omega = \bigcup_{l_0 \in \mathcal{A}} \bigl\{\, l \in \mathbb{Z} : |l - l_0| \le r \,\bigr\}.
\end{equation}
Since insoles are designed to start and stop simultaneously, three candidate anchors are considered heuristically: the exported timeline origin $0$, the start-timestamp offset $l_{\mathrm{head}}$ that aligns the first valid exported samples of the two feet, and the stop-timestamp offset $l_{\mathrm{tail}}$ that aligns their last valid exported samples.
Letting $\mathcal{W}(l)$ denote the start indices of window pairs at shift $l$ that are free of unbridged missing-data gaps and show sufficient plantar-loading activity on both feet, we filter out invalid candidates whose neighbourhood yields no usable windows to define
\begin{equation}
    \label{eq:lr_anchors}
    \mathcal{A} = \Bigl\{\, l_0 \in \{0,\, l_{\mathrm{head}},\, l_{\mathrm{tail}}\} : \bigcap_{|l - l_0| \le r} \mathcal{W}(l) \neq \emptyset \,\Bigr\}.
\end{equation}
The index set $\mathcal{I}_w$ is then obtained by sampling uniformly along the time axis on the common support $\bigcap_{l \in \Omega} \mathcal{W}(l)$ across all shift candidates.
Specifically, we set $r = 30$ and select the longest feasible window length $W \in [256, 768]$ without zero-padding when testing each anchor in \eqref{eq:lr_anchors} and when determining the common support over $\Omega$.
We solve \eqref{eq:lr_alignment} with ties broken in favour of the smallest $|l|$ to obtain the optimal shift $\hat{l}$ and apply it to the right foot via $\mathbf{u}'_R[i] = \mathbf{u}_R[i + \hat{l}]$, leaving the recording unshifted if $\mathcal{A} = \emptyset$.

\subsection*{Validation}

The confidence of insole--reference alignment is assessed from the two-dimensional NCC landscape over which the offset and rate are searched, and from the margin between the selected peak and the best competing peak.
A trustworthy solution gives a single, well-separated peak: its height measures how closely the corrected signals match, and its sharpness measures how tightly the offset and rate adjustment are resolved.
Ambiguity takes two forms.
Firstly, the peak may stretch into a tilted ridge, leaving the offset and rate determined only in combination; the plateau ellipse fitted around the peak gives the area and tilt of the region over which the solution is essentially unchanged.
Secondly, a competing peak may reach a comparable height, usually one gait cycle away because gait is quasi-periodic, and the margin between the two peaks shrinks.
We compute the margin per segment as the peak NCC minus the best NCC at least a fixed lag away, and report its smallest value over segments, so a small margin warns that a grossly different shift explains the recording almost as well.

Signals from other sensors provide further corroborating evidence: the insole force and pressure channels, which do not enter the alignment, are compared with reference kinematics and with laboratory equipment.
Where the reference yields a centre-of-mass acceleration, from marker or IMU kinematics using a de Leva\cite{deleva1996} or model-based centre of mass, or a pelvis proxy, Newton's second law makes the summed insole force proportional to $g + a_y$, where $a_y$ is the vertical acceleration of that estimate.
We compare the two waveforms before and after correction and report their normalised cross-correlation, which falls when the insole and reference times are misaligned.
Where the dataset also records force plates, a pressure walkway, or force shoes, we compare each insole's total force or plantar pressure with the corresponding measurement from that equipment in the same way.
Agreement in either check is treated as corroboration rather than as a guarantee of timing accuracy: vertical centre-of-mass acceleration is not always sufficiently excited, and force- and pressure-sensing equipment has material properties of its own, such as compliance and damping, that shape the measured waveform.

Left--right alignment has no independent time reference, so we assess it with a calibrated probability of desynchronisation and treat that probability as a diagnostic rather than as independent validation.
With the encoder frozen, we fit a logistic regression\cite{niculescumizil2005} on data from held-out validation subjects whose two feet are already on the reference clock, with known shifts injected into the right foot.
The fitted regression maps features of the score-versus-shift curve to the probability that the feet are out of sync by at least 30~ms, which we report for the exported and corrected sequences.
The features are the score at the candidate alignment, the best score within $\pm200$~ms of that alignment, the absolute shift at which that best score occurs, and the peak sharpness.
Generally, we expect recordings requiring larger corrections to have a high probability of desynchronisation before correction and a low probability after correction.

\subsection*{Ethics Statement}

This study uses only previously published, publicly available datasets and collects no new data from human participants or animals.
All datasets were used in accordance with their respective licences and terms of use, and no additional ethical approval is required for this secondary analysis.

%% file: sections/results.tex
\section*{Results}

\subsection*{Insole--Reference Alignment}

In the nine reference datasets, piecewise affine alignment increased the multichannel NCC (fit-pair NCC) and decreased the scaled root-mean-square residual (fit-pair RMS error) in nearly all inertial pairs, and raised Newton second-law validation medians in every dataset (Table~\ref{tab:ref_results}, Appendix Figure~\ref{fig:ds_all}).
We excluded one duplicate \dataset{HUMAPS-4D} take, two negative-control \dataset{WearGait-PD} takes, and one \dataset{HGOM} take without insoles, while \dataset{KEDL} \texttt{Subj06/run\_81} keeps only its right pair.
The nominal alignments of \dataset{UnderPressure} and \dataset{ADL} are obtained by fixing the authors' empty-row removal bug, retaining the samples at their original timestamps, and applying their released synchronisation parameters or algorithm.

\begin{table}[hbtp]
  \centering
  \setlength{\belowcaptionskip}{4pt}
  \caption{Summary of insole--reference alignment across the nine datasets with a motion reference.}
  \label{tab:ref_results}
  \renewcommand{\arraystretch}{1.24}
  \setlength{\tabcolsep}{1.2pt}
  \fontsize{6.2pt}{7.6pt}\selectfont
  \begin{tabular*}{\textwidth}{@{\extracolsep{\fill}} l r rrr rr l rrr l rrr rr @{}}
    \toprule
    & & \multicolumn{3}{c}{Fit NCC} & \multicolumn{2}{c}{Fit RMS\textsuperscript{a}} & \multicolumn{4}{c}{Newton validation NCC} & \multicolumn{4}{c}{Force-device validation NCC} & \multicolumn{2}{c}{Params} \\
    \cmidrule(lr){3-5} \cmidrule(lr){6-7} \cmidrule(lr){8-11} \cmidrule(lr){12-15} \cmidrule(lr){16-17}
    Dataset & Pairs\textsuperscript{b} & Bef. & Aft. & Imp.\textsuperscript{c} & Bef. & Aft. & Proxy & Bef. & Aft. & Imp.\textsuperscript{c} & Device & Bef. & Aft. & Imp.\textsuperscript{c} & $|\hat{\delta}|$ & $|\hat{\rho}|$ \\
    \midrule
    \dataset{Step2Motion}   & 18                     & 0.584 & 0.959 & 100.0 & 4.36 & 1.44 & Hips   & $-$0.084 & 0.905 & 100.0 & ---        & ---   & ---   & ---  & 106   & 100 \\
    \dataset{PRISM}         & 300\textsuperscript{b} & 0.969 & 0.975 & 100.0 & 1.27 & 1.09 & CoM    & 0.880    & 0.893 & 71.3  & ---        & ---   & ---   & ---  & 4     & 135 \\
    \dataset{HUMAPS-4D}     & 636                    & 0.375 & 0.967 & 100.0 & 6.14 & 1.39 & CoM    & $-$0.385 & 0.821 & 100.0 & ---        & ---   & ---   & ---  & 194   & 55  \\
    \dataset{WHIP}          & 2,686                  & 0.828 & 0.893 & 99.8  & 0.76 & 0.63 & Hips   & 0.345    & 0.430 & 72.0  & ---        & ---   & ---   & ---  & 24    & 895 \\
    \dataset{WearGait-PD}   & 3,728\textsuperscript{b} & 0.953 & 0.977 & 99.97 & 1.60 & 1.23 & L-back & 0.551    & 0.586 & 67.0  & Walkway    & 0.942 & 0.947 & 65.3 & 12    & 172 \\
    \dataset{ADL}           & 12\textsuperscript{b}  & 0.926 & 0.954 & 100.0 & 1.24 & 1.04 & CoM    & 0.158    & 0.179 & 100.0 & Force shoe & 0.977 & 0.975 & 58.3 & 15    & 35  \\
    \dataset{KEDL}          & 251                    & 0.964 & 0.984 & 100.0 & 1.59 & 1.05 & CoM    & 0.845    & 0.867 & 67.7  & Treadmill  & 0.980 & 0.976 & 42.5 & 9     & 157 \\
    \dataset{HGOM}          & 18                     & 0.772 & 0.972 & 100.0 & 3.71 & 1.59 & Pelvis & 0.245    & 0.322 & 100.0 & ---        & ---   & ---   & ---  & 5,112 & 211 \\
    \dataset{UnderPressure} & 436                    & 0.932 & 0.969 & 100.0 & 3.32 & 2.25 & CoM    & 0.865    & 0.916 & 92.7  & ---        & ---   & ---   & ---  & 12    & 101 \\
    \bottomrule
  \end{tabular*}
  \par\smallskip
  \noindent{\raggedright\footnotesize Medians before (Bef.) and after (Aft.); $|\hat{\delta}|$ (ms), $|\hat{\rho}|$ (ppm); L-back, lower back; CoM, centre of mass. \textsuperscript{a}~In m/s$^2$. \textsuperscript{b}~Segments equal pairs except \dataset{PRISM} (316) and \dataset{WearGait-PD} (3,748). \textsuperscript{c}~Imp., \% improved.\par}
\end{table}

\begin{figure}[tbp]
  \centering
  \includegraphics[width=\textwidth]{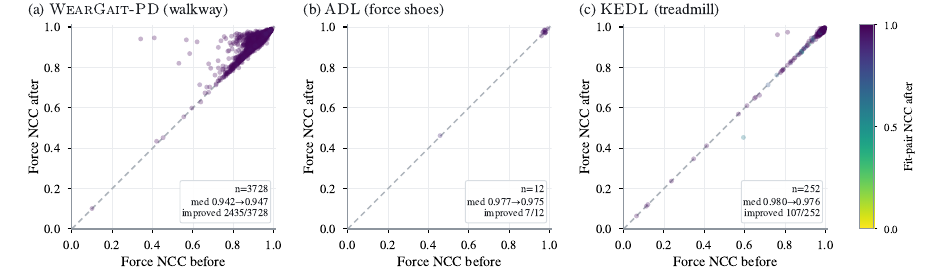}
  \caption{Force-device validation in \dataset{WearGait-PD}, \dataset{ADL}, and \dataset{KEDL}.}
  \label{fig:force_validation}
\end{figure}

Dataset outcomes fell into three patterns.
First, \dataset{HGOM}, \dataset{HUMAPS-4D}, and \dataset{Step2Motion} required the largest offset corrections and started with the lowest baseline fit-pair NCC, yielding the largest fit-pair NCC gains; \dataset{HUMAPS-4D} and \dataset{Step2Motion} also showed the largest gains in Newton validation.
Second, \dataset{PRISM}, \dataset{WearGait-PD}, \dataset{ADL}, \dataset{KEDL}, and \dataset{UnderPressure} started higher and reached post-correction fit-pair NCC medians above 0.95 with moderate rate adjustments.
Third, \dataset{WHIP} also improved in most pairs and takes, though post-correction fit-pair NCC stayed lower and segment rates reached the search-grid bounds.
Independent plantar force and pressure measurements corroborated these IMU-derived corrections across all three datasets with external loading equipment, as shown in Table~\ref{tab:ref_results} and Figure~\ref{fig:force_validation}.
Insole--walkway NCC in \dataset{WearGait-PD} rose in most pairs and increased its median, whereas insole--force-shoe NCC in \dataset{ADL} rose in seven of twelve pairs but its median decreased slightly, and \dataset{KEDL} insole--treadmill NCC remained close to its high baseline with fewer than half of pairs improving.

\begin{figure}[tbp]
  \centering
  \includegraphics[width=\textwidth]{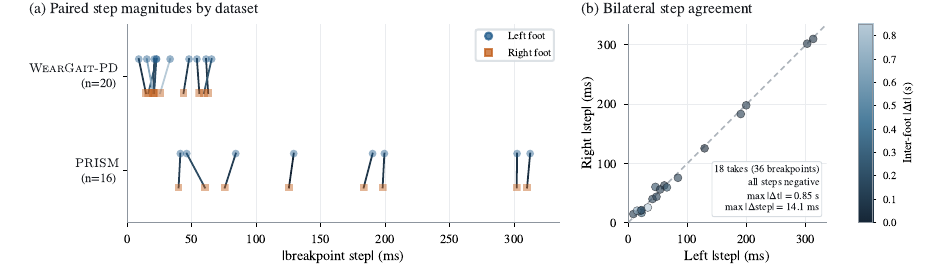}
  \caption{Bilateral breakpoints in \dataset{PRISM} and \dataset{WearGait-PD}. \textbf{a}, Paired step magnitudes per take coloured by $|\Delta t|$. \textbf{b}, Left--right step agreement.}
  \label{fig:breakpoints}
\end{figure}

Confirmed breakpoints, representing abrupt step discontinuities in temporal offset, occurred exclusively as bilateral pairs within individual recordings.
Every confirmed breakpoint across \dataset{PRISM} and \dataset{WearGait-PD} had a negative step ($\Delta\delta_j < 0$), which means that dropped insole samples were omitted without preserving a gap, so subsequent insole timestamps shifted earlier and required a forward shift of $|\Delta\delta_j|$ onto the reference clock.
Across all 18 affected takes, including four takes in which one foot's breakpoint was recovered by partner-guided re-acceptance, left- and right-foot breakpoints agreed closely in both detection time and step magnitude, with inter-foot gaps below 1~s and bilateral differences below 15~ms, as shown in Figure~\ref{fig:breakpoints}.

\begin{figure}[tbp]
  \centering
  \includegraphics[width=\textwidth]{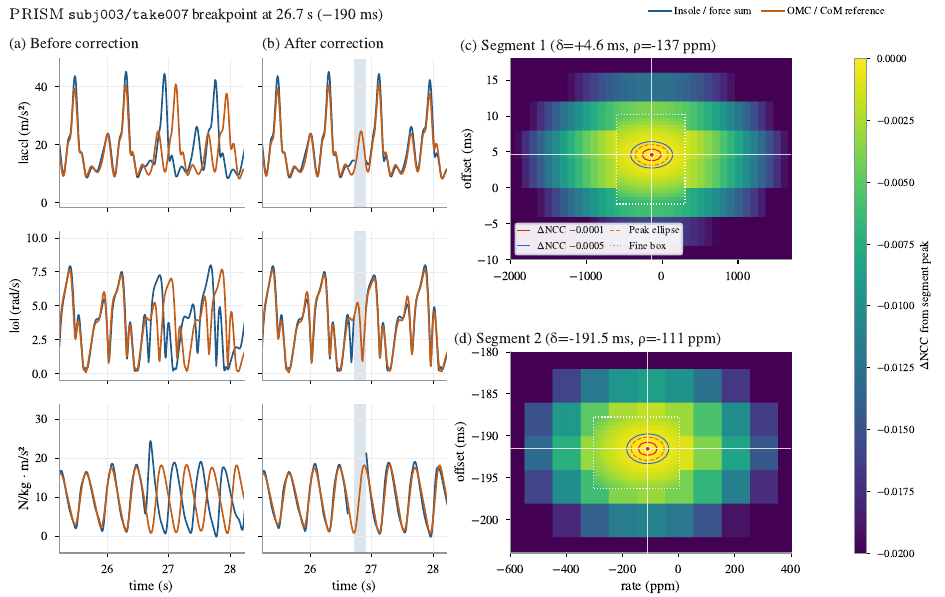}
  \caption{Segmented alignment in \dataset{PRISM} \texttt{subj003/take007}. \textbf{a--b}, Signals before and after correction across the 26.7~s breakpoint (shaded gap). \textbf{c--d}, Segment $\Delta\text{NCC}$ (relative to peak) search landscapes.}
  \label{fig:take_prism}
\end{figure}

\begin{figure}[tbp]
  \centering
  \includegraphics[width=\textwidth]{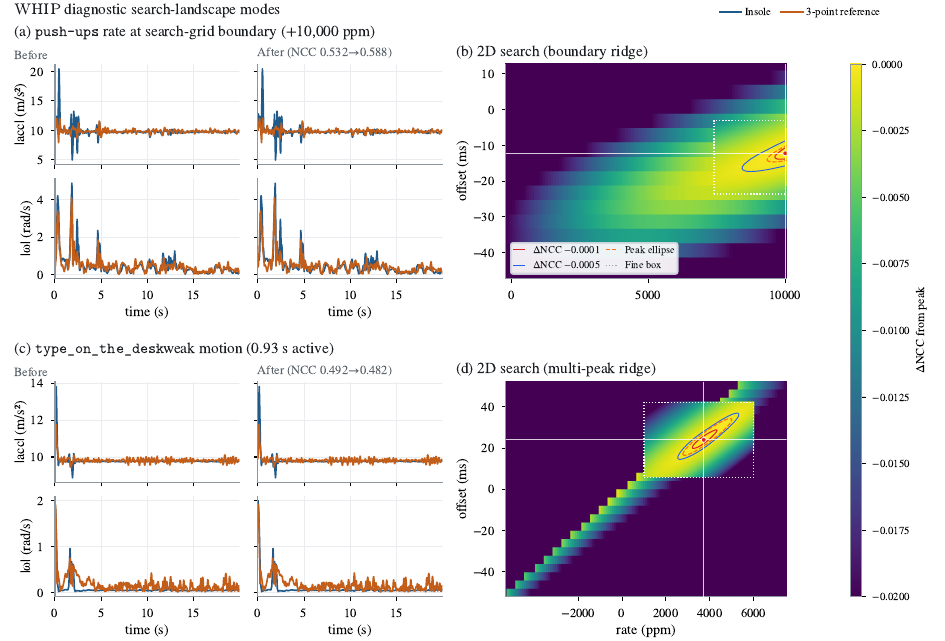}
  \caption{Flagged alignment modes in \dataset{WHIP}. \textbf{a--b}, \texttt{push-ups} boundary ridge at $+10,000$~ppm. \textbf{c--d}, \texttt{type\_on\_the\_desk} multi-peak ridge under weak motion (0.93~s active).}
  \label{fig:takes_whip}
\end{figure}

Representative takes show how signal waveforms and two-dimensional offset--rate NCC search landscapes separate well-resolved fits from flagged ambiguous fits.
In \dataset{PRISM} \texttt{subj003/\allowbreak{}take007}, piecewise affine alignment removes a $-190$~ms step at 26.7~s by restoring the missing-data gap, while both segments yield compact, unimodal peaks inside their fine-search boxes, as shown in Figure~\ref{fig:take_prism}.
By contrast, the two flagged \dataset{WHIP} takes in Figure~\ref{fig:takes_whip} yield elongated ridges across the offset--rate plane.
Specifically, \texttt{actor04\_\allowbreak{}seq1/\allowbreak{}push-ups} forms a narrow tilted ridge reaching the upper rate-grid boundary at $+10,000$~ppm, whereas \texttt{actor03\_\allowbreak{}seq2/\allowbreak{}type\_\allowbreak{}on\_\allowbreak{}the\_\allowbreak{}desk} has weak foot motion, with 0.93~s of active motion, and forms a broad multi-peak ridge with a 0.027 margin between competing peaks.

\subsection*{Left--Right Synchronisation}

\begin{figure}[bp]
  \centering
  \includegraphics[width=\textwidth]{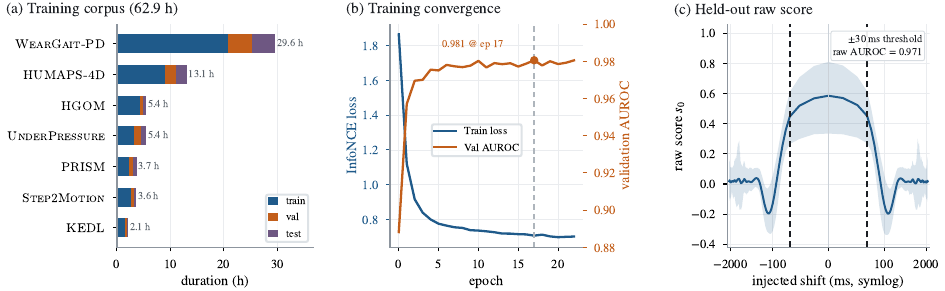}
  \caption{Left--right synchronisation training and raw score. \textbf{a}, Split corpus duration. \textbf{b}, Loss and validation AUROC. \textbf{c}, Held-out raw score $s_0$ (mean and 5th--95th percentile band) versus shift.}
  \label{fig:lr_training}
\end{figure}

\begin{figure}[bp]
  \centering
  \includegraphics[width=\textwidth]{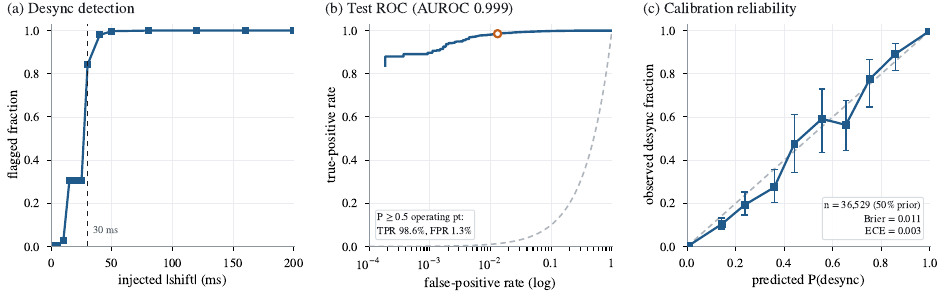}
  \caption{Held-out evaluation of the four-feature logistic head ($n=36,529$). \textbf{a}, Flagged share versus shift. \textbf{b}, Test ROC (circle at $P=0.5$). \textbf{c}, Calibration reliability (ten equal-width bins, 50\% prior).}
  \label{fig:lr_heldout}
\end{figure}

The contrastive synchronisation model converged smoothly and separated aligned from shifted windows across all held-out test datasets.
During training on subject-split intervals from seven reference-aligned datasets, InfoNCE loss dropped rapidly while validation AUROC peaked at epoch~17, as shown in Figure~\ref{fig:lr_training}a and Figure~\ref{fig:lr_training}b.
On held-out subjects, the zero-shift encoder score $s_0$ peaks sharply at zero offset, dips below zero across moderate offsets of both signs, and settles near zero at larger shifts, yielding an overall test AUROC of 0.971, as shown in Figure~\ref{fig:lr_training}c.
Combining $s_0$ with the local peak score, peak offset magnitude, and peak sharpness in the logistic regression head raised test AUROC across all seven datasets, from 0.973--0.990 to 0.998--1.000 per dataset and from 0.971 to 0.999 overall.
Predicted probabilities from this head matched empirical desynchronisation fractions under a 50\% prior along the calibration diagonal, as shown in Figure~\ref{fig:lr_heldout}b and Figure~\ref{fig:lr_heldout}c.
Across injected shifts, flagged fractions stayed below 3\% up to 10~ms, rose steeply across the 30~ms threshold, and reached near-complete detection from 50~ms onwards, as shown in Figure~\ref{fig:lr_heldout}a.

\begin{figure}[tbp]
  \centering
  \includegraphics[width=\textwidth]{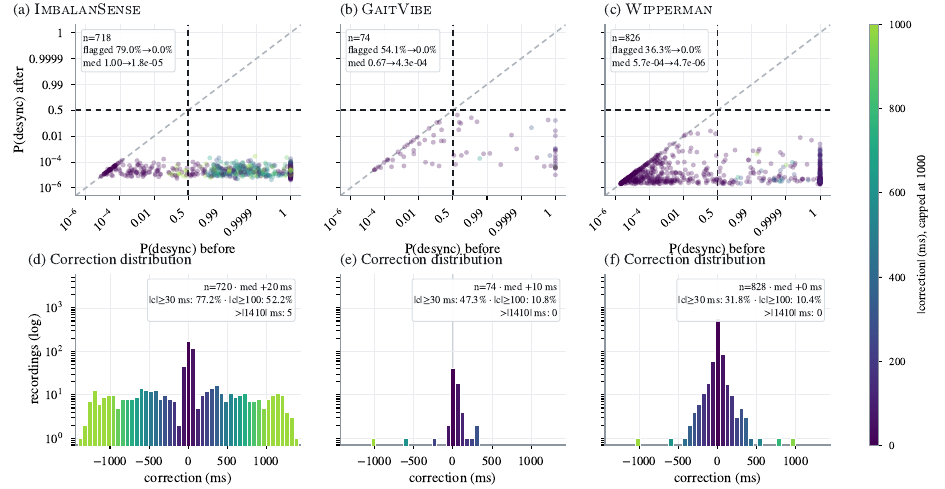}
  \caption{Left--right synchronisation audit in \dataset{ImbalanSense}, \dataset{GaitVibe}, and \dataset{Wipperman}. \textbf{a--c}, Before--after $P(\text{desync})$ on logit axes. \textbf{d--f}, Estimated correction distributions.}
  \label{fig:lr_audit}
\end{figure}

\begin{figure}[tbp]
  \centering
  \includegraphics[width=\textwidth]{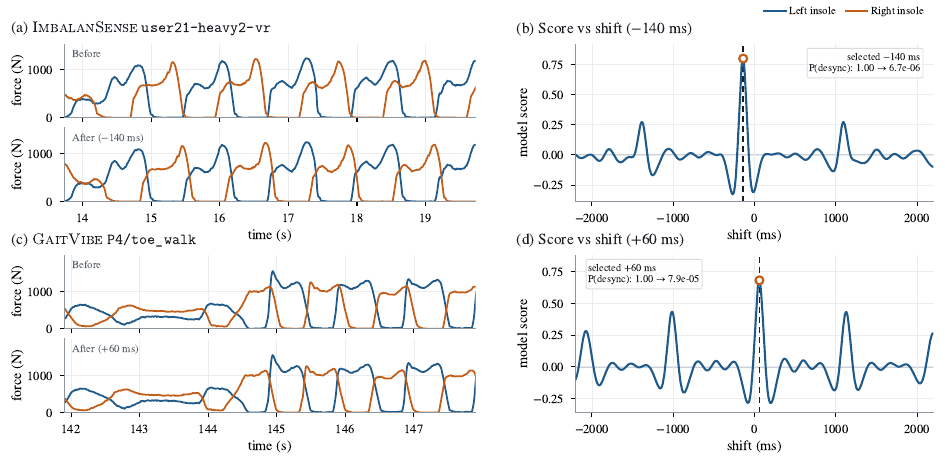}
  \caption{Representative left--right corrections. \textbf{a--b}, \dataset{ImbalanSense} \texttt{user21-heavy2-vr} waveforms and unimodal score curve. \textbf{c--d}, \dataset{GaitVibe} \texttt{P4/toe\_walk} waveforms and periodic score curve.}
  \label{fig:lr_examples}
\end{figure}

Applying the trained synchronisation model to the three datasets without a continuous external reference eliminated all flagged desynchronisation cases in each dataset.
Before correction, flagged shares ranged from over one-third of recordings in \dataset{Wipperman} to over half in \dataset{GaitVibe} and nearly four-fifths in \dataset{ImbalanSense}, as shown in Figure~\ref{fig:lr_audit}a--c.
Shifting the right insole stream removed every flagged case across all three datasets, kept all post-correction probabilities below 0.5, and lowered each dataset's median by two to nearly five orders of magnitude.
Estimated correction magnitudes further separated \dataset{ImbalanSense} from the other two datasets, as shown in Figure~\ref{fig:lr_audit}d--f: \dataset{ImbalanSense} extended past 1~s in a small tail with over three-quarters shifted by at least 30~ms and over half by 100~ms or more, whereas \dataset{GaitVibe} and \dataset{Wipperman} stayed within 40~ms of zero in their central quartiles with around one in ten reaching 100~ms.
Two representative recordings in Figure~\ref{fig:lr_examples} illustrate unimodal and periodic multi-peak score curves: in \dataset{ImbalanSense} \texttt{user21-heavy2-vr}, a $-140$~ms shift aligns bilateral loading under a single dominant peak, whereas in \dataset{GaitVibe} \texttt{P4/toe\_walk}, a $+60$~ms shift aligns alternating stance phases under a primary peak rising above symmetric stride-cycle side peaks.

%% file: sections/discussion.tex
\section*{Discussion}

We structure this discussion in a question-and-answer format to interpret the audit findings and guide dataset reuse.
We begin with what the audit reveals across public OpenGo datasets and which corrected releases are ready for downstream reuse.
Next, we explain why Newton and force-device validation NCC sometimes fails to improve, why we fixed the empty-row removal bug before nominal alignment in \dataset{UnderPressure} and \dataset{ADL}, and why breakpoints exist.
We then examine why downstream studies appeared to succeed on misaligned data and what lessons this audit offers for creating similar new datasets.
Finally, we consider the limitations of this work.

\textbf{What do the audit results reveal about temporal alignment in public OpenGo datasets?}
Temporal misalignment is widespread across public OpenGo datasets, affecting both direct OpenGo exports and datasets released as synchronised.
Content-based alignment corrected median offsets spanning 4--5,112~ms across the nine datasets with a continuous motion reference, as shown in Table~\ref{tab:ref_results}, and eliminated all flagged desynchronisation of at least 30~ms across the three without a continuous reference.
These findings confirm four sources of timing error.
First, exporting both insoles onto a common time axis does not ensure left--right synchrony: over half of \dataset{ImbalanSense} recordings required shifts of 100~ms or more, with a small tail past 1~s, and around one in ten recordings in \dataset{GaitVibe} and \dataset{Wipperman} reached 100~ms.
Second, aligning only discrete events or limited terminal segments leaves residual error across the full recording, as shown by median adjustments of 12~ms in offset and 101~ppm in clock rate in \dataset{UnderPressure} despite jumps at the start and end, and of 15~ms in offset and 35~ppm in clock rate in \dataset{ADL} despite seated foot taps.
Third, unmodelled clock-rate differences cause initially aligned signals to diverge over long recordings: excluding \dataset{WHIP}, whose segment rates reached the search-grid bounds, median absolute rate adjustments spanned 35--211~ppm across the remaining eight reference datasets, which is enough to accumulate tens of milliseconds over multi-minute recordings.
Fourth, omitting dropped samples without preserving timestamps compresses subsequent time axes and creates breakpoints.

\textbf{Which corrected datasets are ready for reuse, and which require filtering or exclusion?}
Ten of the twelve audited datasets are ready for reuse after correction, whereas \dataset{KEDL} requires pair-level filtering and the \dataset{WHIP} corrections should not be used directly.
All three datasets without a continuous reference eliminated flagged desynchronisation, while the remaining seven reference-aligned datasets reached post-correction fit-pair NCC medians above 0.95 once the takes excluded in the Results are omitted.
For \dataset{KEDL}, although the median fit-pair NCC reached 0.984, low-excitation trials such as the squat tasks\cite{wang2023} yielded lower agreement, so we recommend retaining pairs with a post-correction fit-pair NCC of at least 0.9.
By contrast, \dataset{WHIP} showed a lower post-correction fit-pair NCC median of 0.893 and a median absolute rate adjustment of 895~ppm, with search landscapes forming boundary ridges at $\pm 10,000$~ppm or multi-peak ridges with small margins, as shown in Figure~\ref{fig:takes_whip}.
These artefacts arise because the release splits sessions into 20~s clips, downsamples all signals to 30~Hz, and includes upper-limb or nearly static tasks such as push-ups and desk typing\cite{boscolo2026}; without continuous recordings at the native sampling rate, offset and clock rate remain coupled and cannot be reliably recovered.

\textbf{Why does Newton and force-device validation NCC sometimes fail to improve?}
When the baseline validation NCC is already high and the required shift is small, a nearly unchanged value is expected.
When the two signals can reach only a low correlation at any shift, alignment does not guarantee a higher NCC, and fluctuations between nearly unrelated signals carry little meaning.
In the Newton validation, single-point proxies, weak vertical acceleration, and external supports such as chairs or handrails lower the correlation attainable against total force.
In the force-device validation, incomplete recording coverage and differences in what the devices measure also limit correlation.
By contrast, recordings in which a high baseline validation NCC drops after correction present a more interesting case.
For the force-device validation, we suspect that OpenGo's total force and the force-device signal differ even when properly aligned.
Specifically, the devices have distinct compliance and damping, OpenGo exhibits loading and unloading lag\cite{stoggl2017,cramer2022}, and converting in-shoe plantar pressure is not equivalent to measuring external force or walkway pressure.
If the original placement happened to offset part of this difference, as force-aligned baselines in \dataset{KEDL}\cite{wang2023} and \dataset{ADL}\cite{castellaz2025data} may have done, restoring motion-based alignment exposes it and lowers the validation NCC.
For the Newton validation, similarly, OpenGo total force is shaped by insole material properties and converted from plantar pressure, so it may not strictly equal true vertical ground reaction force.
Removing a timing error that happened to compensate for that discrepancy can therefore lower the Newton validation NCC.

\textbf{Why did we fix the empty-row removal bug before nominal alignment instead of relying on breakpoint search?}
We had two reasons for fixing the empty-row removal bug before nominal alignment in \dataset{UnderPressure} and \dataset{ADL}, rather than keeping the bug in their nominal alignments and relying on breakpoint search for segmented alignment.
First, breakpoint search is designed to detect larger offset jumps, so small 10--20~ms steps from removing empty rows would be missed.
Second, because our goal is to make the final corrected alignment usable, retaining samples at their original timestamps first and using a single-segment fit is a better choice.
For \dataset{ADL}, we could re-run the released synchronisation code on those timestamps\cite{castellaz2025data}, whereas we found no corresponding script in the \dataset{UnderPressure} release.
Even if we re-implemented the algorithm described in the paper\cite{mourot2022}, we could not be sure it matched the authors' original implementation.
We therefore did not recompute the nominal alignment of \dataset{UnderPressure}, and instead applied the released synchronisation parameters\cite{hoyet2025data} to those timestamps as a safer approximation.

\textbf{Why do breakpoints exist?}
Every confirmed breakpoint in \dataset{PRISM}\cite{hori2026} and \dataset{WearGait-PD}\cite{anderson2026} has a negative step with $\Delta\delta_j < 0$, indicating that missing intervals were closed up rather than kept at their original timestamps.
Because neither dataset releases its raw insole timestamps nor its import scripts, we cannot inspect their processing code directly.
We suspect, however, that these steps stem from the same timestamp-handling issue we found in \dataset{UnderPressure} and \dataset{ADL}.
Whenever empty rows in OpenGo exports are discarded, or wireless dropouts\cite{moticonSyncNote} are not fully preserved as empty frames during export or import, placing later samples continuously onto a uniform grid compresses the lost duration into a negative step.

\textbf{Why did downstream studies appear to succeed despite substantial temporal misalignment?}
Downstream studies appeared to succeed on misaligned data for three reasons.
First, sequence models with multi-frame temporal context can absorb moderate offsets between streams\cite{tsai2019,kostolani2026}.
The models in \dataset{UnderPressure}\cite{mourot2022}, \dataset{Step2Motion}\cite{ponton2026}, \dataset{WHIP}\cite{boscolo2026}, and the action-recognition benchmark of \dataset{HUMAPS-4D}\cite{dabrowski2026} all operate over multi-frame windows.
Second, common evaluation metrics do not isolate timing errors.
Joint position error, window-level action accuracy, and contact F1 assess task output without testing millisecond-level alignment between streams.
Third, some gait pipelines do not require synchronised time series at all.
For example, the classification pipeline in \dataset{ImbalanSense}\cite{liu2026data} uses recording-level summary features, while \dataset{Wipperman}\cite{wipperman2024} evaluates separate single-foot classifiers on stance-normalised vertical ground reaction forces.
This tolerance, however, does not transfer to time-sensitive tasks such as inverse dynamics\cite{lemaire2024}, temporal gait analysis\cite{winter2009}, and bilateral symmetry assessment\cite{sadeghi2000}.

\textbf{What lessons does this audit offer for creating similar new datasets?}
To avoid hidden timing errors and make datasets more reusable, we recommend five practices.
\begin{itemize}[leftmargin=*,topsep=3pt,itemsep=2pt,parsep=0pt,partopsep=0pt]
  \item For OpenGo, do not trust exported left--right alignment or app triggers, and do not discard empty rows during parsing.
  Check for similar issues when using other wireless insoles.
  \item Model clock-rate differences in addition to constant offsets, as several audited datasets showed consistent clock drift across recordings.
  \item Fit alignment parameters using all usable data across the recording rather than isolated events or local windows, to avoid residual error and obtain a globally reliable fit.
  \item Prefer motion signals over force-sensing equipment for temporal alignment, because force matching can mix non-temporal differences such as compliance, damping, and loading lag into the timing estimate.
  \item Share files in open, general-purpose formats instead of proprietary containers such as the MATLAB tables in \dataset{Force Scaling}\cite{zelik2026}, include import and synchronisation scripts, and verify alignment before release, so others can parse, reproduce, and reuse the data directly.
\end{itemize}

\textbf{What are the limitations of this work?}
We have identified the following limitations.
First, insole--reference alignment is unreliable when motion-capture quality is low, as in \dataset{WHIP}, because noisy or heavily downsampled kinematics cannot accurately reproduce foot acceleration and angular velocity.
Second, even with high-quality motion capture, any discrepancy between the chosen foot reference point and the actual location of the insole IMU affects waveform matching and the resulting time maps.
Although we chose the OMC and IMC reference points carefully, we cannot verify that they coincide with the insole IMU, so users requiring strict timing accuracy should calibrate the insole IMU's position on the foot.
Third, content-based alignment requires sufficient foot motion; nearly static or low-excitation tasks produce ambiguous NCC search landscapes for insole--reference alignment and insufficient active windows for left--right alignment.
Fourth, in purely periodic gait without transitions or stride-to-stride variation, different alignment parameters can yield comparable multichannel NCC values or comparable left--right synchronisation model scores, leaving competing peaks difficult to separate.
Fifth, left--right alignment models only a constant frame shift and does not account for clock drift between the two insoles, so timing error from unmodelled clock-rate differences can accumulate over long recordings.
Finally, because none of the audited datasets provide ground-truth timing, we cannot measure absolute timing error directly and instead rely on Newton validation, force-device validation, and calibrated probabilities of desynchronisation to check consistency.

%% file: sections/data-availability.tex
\section*{Data Availability}

Audit results will be released in the future.
For now, a user can use the released code to run the audits and generate results.

%% file: sections/code-availability.tex
\section*{Code Availability}

Code is publicly available at \url{https://github.com/ErcBunny/temporal-align-opengo-data}.

%% file: sections/references.tex

%% file: sections/appendix.tex
\clearpage
\appendix
\section*{Appendix: Per-Dataset Alignment Summaries}
\renewcommand{\thefigure}{A\arabic{figure}}
\setcounter{figure}{0}

This appendix provides the complete per-dataset scatter summaries, shown in Figure~\ref{fig:ds_all}, corresponding to Table~\ref{tab:ref_results}.

\begin{figure}[H]
  \centering
  \includegraphics[width=\textwidth]{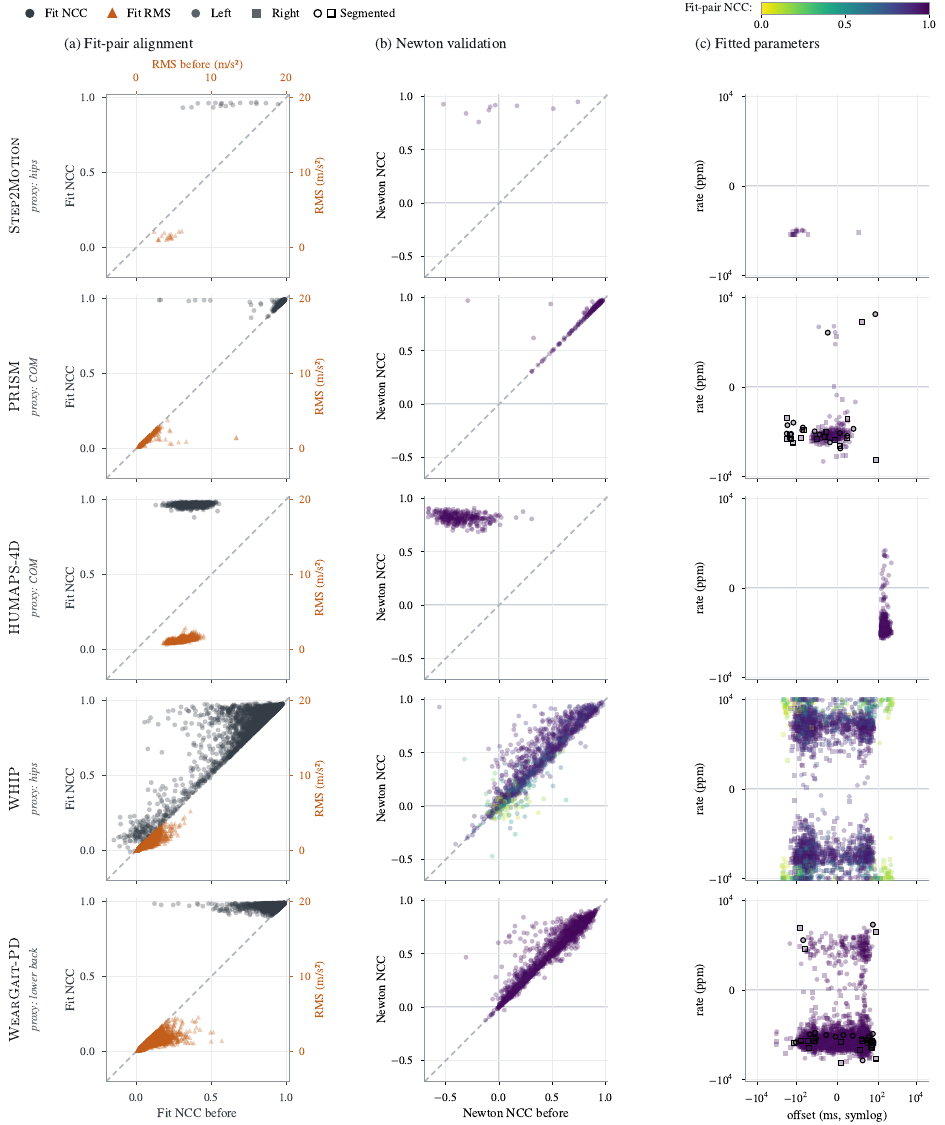}
  \caption{Per-dataset insole--reference alignment summaries across the nine datasets with a continuous motion reference (part~1: \dataset{Step2Motion}, \dataset{PRISM}, \dataset{HUMAPS-4D}, \dataset{WHIP}, and \dataset{WearGait-PD}), with summary statistics in Table~\ref{tab:ref_results}. \textbf{a}, Before--after fit-pair NCC (charcoal circles, bottom/left axes) and RMS error (amber triangles, top/right axes). \textbf{b}, Before--after Newton second-law NCC at each dataset's stated proxy, coloured by post-correction fit-pair NCC. \textbf{c}, Fitted segment offset $\hat{\delta}$ versus rate adjustment $\hat{\rho}$ on symlog axes for left (circles) and right (squares) feet, with black outlines marking segmented feet.}
  \label{fig:ds_all}
\end{figure}

\begin{figure}[tbp]
  \ContinuedFloat
  \centering
  \includegraphics[width=\textwidth]{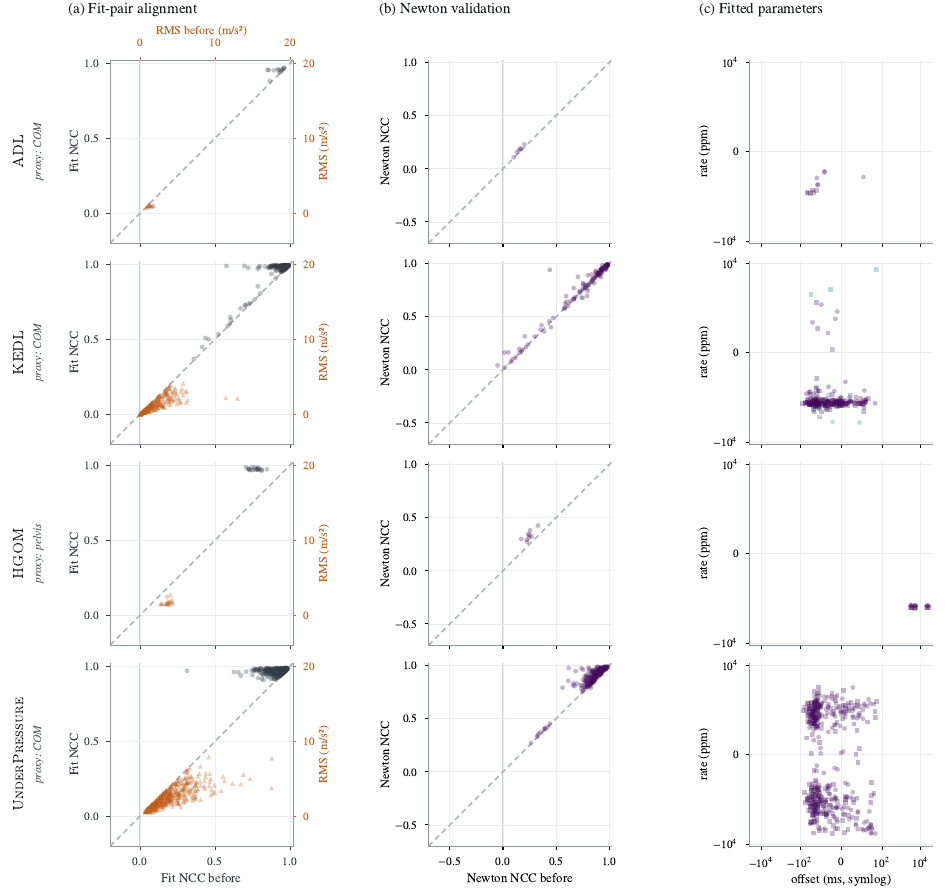}
  \caption{Per-dataset insole--reference alignment summaries, continued (part~2: \dataset{ADL}, \dataset{KEDL}, \dataset{HGOM}, and \dataset{UnderPressure}).}
\end{figure}